%% file: main.tex
\documentclass[letterpaper,10pt,conference]{ieeeconf}

\IEEEoverridecommandlockouts
\usepackage[T1]{fontenc}
\usepackage[utf8]{inputenc}
\usepackage{amsmath,amssymb}
\usepackage{graphicx}
\usepackage{xcolor}
\usepackage{booktabs}
\usepackage{array,multirow,makecell,pifont}
\usepackage[export]{adjustbox}
\usepackage[ruled,vlined]{algorithm2e}
\usepackage{microtype}
\usepackage{placeins}
\usepackage{float}
\usepackage{stfloats}
\usepackage{cite}
\usepackage{url}

\makeatletter
\let\NAT@parse\undefined
\makeatother
\usepackage{hyperref}

\definecolor{sciblue}{RGB}{0,0,255}
\hypersetup{
    colorlinks=true,
    linkcolor=sciblue,
    citecolor=sciblue,
    urlcolor=magenta,
    breaklinks=true
}

\graphicspath{{images/}}

\title{ObliqueLoc: Continuous Oblique-View UAV Geo-Localization Using a Georeferenced 2D Map}

\author{Yu Liu, Xiaoran Zhang, Kejie Li, and Huaxin Xiao%
	\thanks{Yu Liu and Xiaoran Zhang contributed equally to this work.
		(Corresponding author: Huaxin Xiao.)}%
	\thanks{Yu Liu, Xiaoran Zhang, Kejie Li, and Huaxin Xiao are
		with the College of Systems Engineering, National University
		of Defense Technology, Changsha 410073, China
		(e-mail: \{liuyu20, zhangxiaoran, likejie23, xiaohuaxin\}@nudt.edu.cn).}}

\begin{document}

\maketitle
\thispagestyle{empty}
\pagestyle{empty}

\input{sec/0_abstract}
\input{sec/1_introduction}
\input{sec/2_related_work}
\input{sec/3_method}
\input{sec/4_experiments}
\input{sec/5_conclusion}

\FloatBarrier
\bibliographystyle{IEEEtran}
\bibliography{IEEEabrv,obliqueloc}

\end{document}

%% file: sec/0_abstract.tex
\begin{abstract}
Continuous geo-localization of oblique-view UAV imagery is challenging when a reference map provides horizontal coordinates but no landmark elevations. We present ObliqueLoc, a framework that estimates horizontal position and heading from monocular image sequences using a georeferenced 2D map without map-side elevation or a preconstructed 3D reference model. Given calibrated camera intrinsics, pitch and roll, relative height, and an initial geographic prior, ObliqueLoc reconstructs local geometry from overlapping image windows and aligns its horizontal projection with the map to recover metric scale and an initial global trajectory. It then refines horizontal position and heading through bearing constraints that do not require reconstructed landmark depths. An uncertainty-aware temporal estimator connects successive windows, guides map search, and propagates estimates when visual updates are unavailable. We also introduce ObliqueUAV, a real-world benchmark comprising 139 trajectories and 145,166 sampled frames with frame-level reference poses. Experiments on MovingDrone and ObliqueUAV evaluate localization accuracy and output continuity. On ObliqueUAV, the proposed method achieves 100\% valid-output coverage and a median horizontal error of 3.386~m. These results support map-referenced localization without map-side elevation, while highlighting limitations in heading accuracy and computational cost.
\end{abstract}

%% file: sec/1_introduction.tex
\section{Introduction}
\label{sec:introduction}

Reliable global positioning is essential for autonomous Unmanned Aerial Vehicle (UAV) operation. When Global Navigation Satellite System (GNSS) measurements are degraded or unavailable, Visual Geo-localization (VG) provides an alternative by associating onboard imagery with geo-referenced maps. Continuous UAV operation requires estimating global position and heading throughout a flight. This is particularly challenging under oblique views, where large viewpoint differences between onboard images and overhead maps complicate image association and pose estimation, making it necessary to recover a geographically consistent trajectory from successive observations.

\begin{figure}[!t]
	\centering
	\includegraphics[width=\linewidth]{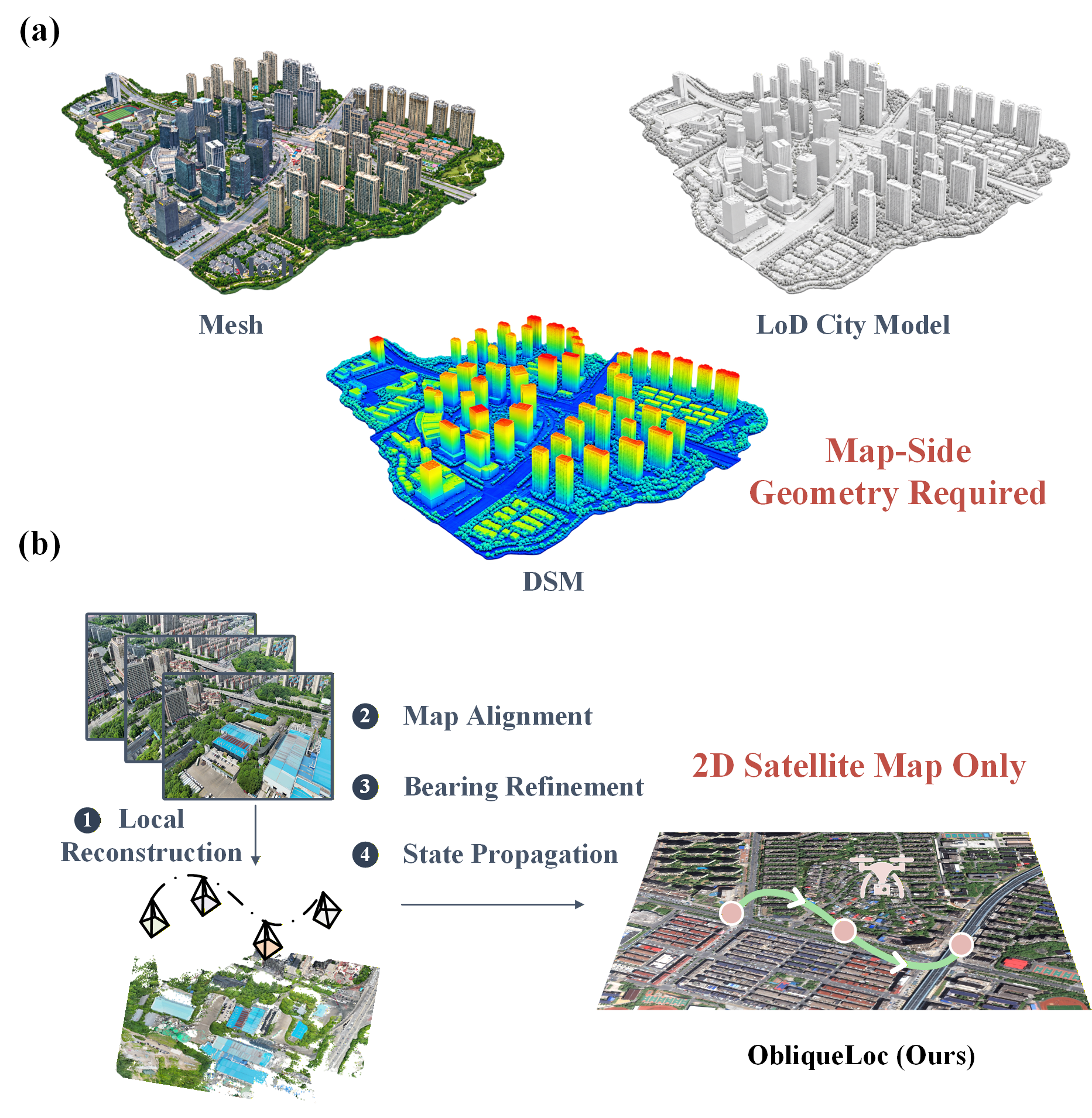}
	\caption{Comparison of map requirements for oblique-view UAV geo-localization. (a) Existing geometric approaches rely on map-side elevation or preconstructed 3D models. (b) ObliqueLoc reconstructs local geometry online and uses a 2D satellite map as its only global map reference.}
	\label{fig:diagram}
\end{figure}

As shown in Fig.~\ref{fig:diagram}(a), existing geometric approaches rely on map-side geometry, including textured meshes, Level-of-Detail (LoD) city models, and Digital Surface Models (DSMs)~\cite{yan2023renderandcompare,zhu2024lodloc,dhaouadi2026orthotrack}. Acquiring, storing, and maintaining such geometry can be costly, especially over large or changing areas. Approaches using only 2D satellite maps retrieve coarse locations through satellite-tile retrieval or predict continuous positions through pose regression~\cite{zheng2020university1652,liu2026bearinguav,li2026unicvgl}. However, 2D satellite maps provide horizontal coordinates without landmark elevations, so image-to-map matches cannot directly form the 2D--3D correspondences required by conventional geometric pose solvers.

Scene geometry can instead be recovered from onboard image sequences. SLAM systems such as ORB-SLAM3~\cite{campos2021orbslam3} estimate camera motion and local geometry, while learned methods such as VGGT~\cite{wang2025vggt} and SLAM3R~\cite{liu2025slam3r} recover geometry from multiple views. However, these estimates are expressed in local coordinate frames. Without metric priors, monocular reconstruction suffers from scale ambiguity, and sequential estimation can accumulate drift. Therefore, connecting sequence-derived geometry to a geo-referenced 2D satellite map requires metric alignment and global corrections to maintain localization accuracy over time.

To address these challenges, we propose ObliqueLoc, a continuous oblique-view UAV geo-localization framework that uses a geo-referenced 2D satellite map as its only global map reference (Fig.~\ref{fig:diagram}(b)). We evaluate ObliqueLoc on the synthetic MovingDrone benchmark and our newly constructed real-world ObliqueUAV dataset to assess localization accuracy and continuity.

The main contributions are summarized as follows:

\begin{itemize}
	\item We propose ObliqueLoc, which integrates online local reconstruction and map alignment, depth-decoupled bearing refinement for horizontal position and yaw, and uncertainty-regulated temporal estimation across windows, without map-side elevation or preconstructed 3D maps.
	
	\item We introduce ObliqueUAV, a real-world benchmark comprising 139 oblique-view trajectories and 145,166 frames, with geo-referenced orthophotos and frame-level global poses for evaluating localization accuracy and continuity.
	
    \item We conduct comparative experiments and ablation studies on the public MovingDrone benchmark and our real-world ObliqueUAV dataset. ObliqueLoc achieves localization accuracy comparable to DSM-dependent methods.
\end{itemize}

%% file: sec/2_related_work.tex
\section{Related Work}
\label{sec:related}

We review UAV localization using map-side geometry and 2D satellite maps, as well as local geometry estimation from image sequences.

\subsection{UAV Localization with Map-Side Geometry}

Existing methods use map-side geometry for oblique-view UAV localization. Render-and-Compare~\cite{yan2023renderandcompare} and UAVD4L~\cite{wu2024uavd4l} rely on preconstructed 3D scenes, while LoD-Loc and its variants use city models~\cite{zhu2024lodloc,zhu2025lodlocv2,peng2026lodlocv3}. AnyVisLoc~\cite{ye2025anyvisloc} and AerialExtreMatch~\cite{wu2026aerialextrematch} use satellite imagery or orthophotos with DSMs. OrthoLoC~\cite{dhaouadi2025ortholoc}, OrthoTrack~\cite{dhaouadi2026orthotrack}, PiLoT~\cite{cheng2026pilot}, and AeroMap3D~\cite{deng2026aeromap3d} also rely on map-side 3D constraints. However, acquiring, storing, and maintaining such geometry can be costly, especially over large or changing areas.

\subsection{UAV Localization with 2D Satellite Maps}
Methods using 2D satellite maps mainly include satellite-tile retrieval and pose regression. Retrieval-based approaches, exemplified by University-1652~\cite{zheng2020university1652} and OffNadirLoc~\cite{qiao2026offnadirloc}, provide approximate locations limited by tile granularity. Bearing-UAV~\cite{liu2026bearinguav} regresses position and heading, while Uni-CVGL~\cite{li2026unicvgl} combines local reconstruction and bird's-eye rendering with retrieval and 3-DoF pose regression. However, metric pose estimation under oblique views remains challenging without explicit map elevation.

\subsection{Local Geometry Estimation from Image Sequences}
Visual SLAM systems such as ORB-SLAM3~\cite{campos2021orbslam3} estimate camera motion and local geometry through tracking and geometric optimization. VGGT~\cite{wang2025vggt} predicts camera parameters and dense geometry, while SLAM3R~\cite{liu2025slam3r} extends learned reconstruction to image sequences. However, these methods operate in local coordinate frames. Monocular reconstruction without metric priors remains subject to scale ambiguity, and sequential estimation may accumulate drift without global constraints.

ObliqueLoc instead combines local geometry reconstructed from image sequences with a geo-referenced 2D satellite map for continuous localization without map-side elevation.

%% file: sec/3_method.tex
\section{Method}
\label{sec:method}

\begin{figure*}[!t]
  \centering
  \includegraphics[width=0.9\textwidth]{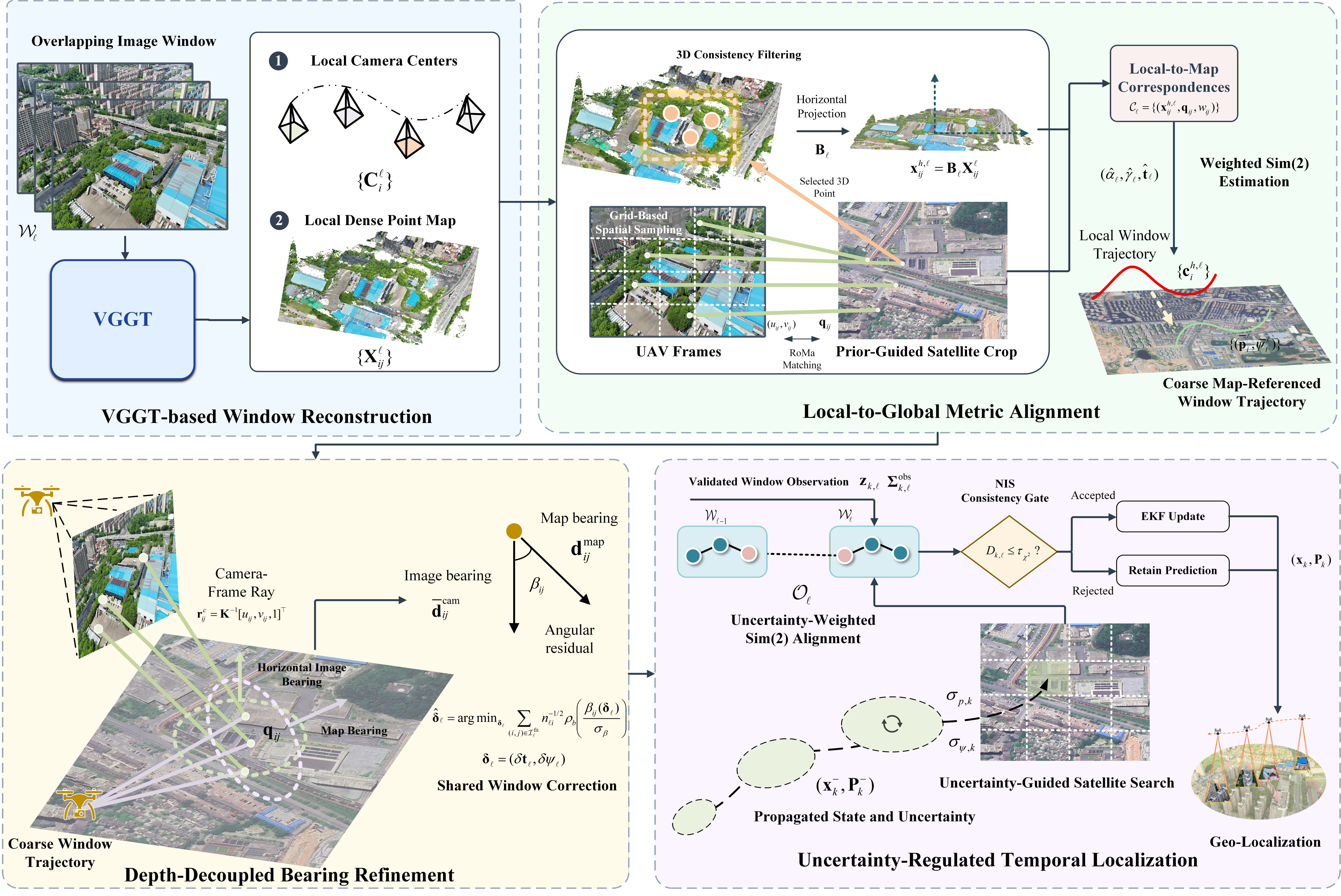}
  \caption{Overview of ObliqueLoc. Overlapping image windows are reconstructed locally and aligned with a georeferenced 2D map. Horizontal bearing constraints refine the window trajectory, while temporal state propagation guides subsequent map search and validates visual updates. No map-side elevation is used.}
  \label{fig:pipeline}
\end{figure*}

\subsection{Overview}

Given a monocular UAV sequence $\mathcal{I}=\{I_t\}_{t=1}^{N}$ and a geo-referenced 2D satellite map, ObliqueLoc estimates the horizontal position and heading of every frame. The calibrated intrinsic matrix $\mathbf K$, onboard pitch and roll, relative height, and an initial geographic prior are assumed available. The overall pipeline is shown in Fig.~\ref{fig:pipeline}. The sequence is processed in overlapping temporal windows. For each window, ObliqueLoc first reconstructs local geometry and aligns it with the satellite map to recover metric scale and an initial global trajectory. It then refines the window trajectory using bearing constraints that do not depend on reconstructed scene depth. Finally, a temporal estimator connects independently reconstructed windows, regulates satellite search using predicted uncertainty, and rejects map observations that are inconsistent with the propagated state. Validated window estimates provide map-referenced positions, while the temporal state supplies headings and fallback positions when a visual update is unavailable.

\subsection{Aligning Local Reconstruction with Satellite Map}
\label{sec:alignment}

We divide $\mathcal I$ into temporal windows $\{\mathcal W_\ell\}_{\ell=1}^{L}$. The $\ell$-th window is defined as follows:
\begin{equation}
\mathcal W_\ell
=
\left\{I_{\tau_{\ell,i}}\right\}_{i=1}^{N_\ell},
\label{eq:window}
\end{equation}
where $\ell$ indexes the window, $i$ is the local frame index, $\tau_{\ell,i}$ maps it to the global frame index, and $N_\ell$ is the number of frames in the window.

Adjacent windows overlap so that their local reconstructions can subsequently be connected.

For each $\mathcal W_\ell$, VGGT~\cite{wang2025vggt} reconstructs scene points $\mathbf X_{ij}^{\ell}\in\mathbb R^3$ and camera centers $\mathbf C_i^{\ell}\in\mathbb R^3$ in a window-local coordinate frame. The index $j$ identifies a reconstructed point observed in frame $i$. Because this monocular reconstruction has an unknown metric scale and orientation, it must be related to the satellite map before it can provide global poses.

The first window uses the available geographic prior, whereas each subsequent window uses the state propagated by the temporal estimator. These priors identify the satellite region visible in each UAV frame. For local frame $i$, let $k=\tau_{\ell,i}$ and define its predicted horizontal position and heading as $\mathbf p_i^{\mathrm{prior}}=[E_k^-,N_k^-]^\top$ and $\psi_i^{\mathrm{prior}}=\psi_k^-$, respectively. Their uncertainties are summarized by $\sigma_{p,k}$ and $\sigma_{\psi,k}$. Using the predicted heading, the measured pitch and roll, and the relative height $h_i$ above a nominal ground plane, we rotate each sampled image ray into the East--North--Up (ENU) frame. Let $\mathbf r_{im}^{e}=[r_{im,x}^{e},r_{im,y}^{e},r_{im,z}^{e}]^\top$ denote the resulting unit direction of ray $m$. Its approximate ground intersection is:
\begin{equation}
\mathbf g_{im}
=
\mathbf p_i^{\mathrm{prior}}
-
\frac{h_i}{r_{im,z}^{e}}
\begin{bmatrix}
r_{im,x}^{e}\\
r_{im,y}^{e}
\end{bmatrix},
\label{eq:footprint}
\end{equation}
where $\mathbf g_{im}\in\mathbb R^2$ is expressed in global map coordinates.

We discard near-horizontal rays and intersections outside the valid distance range. The remaining intersections define the nominal footprint. The position uncertainty $\sigma_{p,k}$ expands its spatial margin, while the heading uncertainty $\sigma_{\psi,k}$ determines the evaluated yaw range, yielding the satellite crop for matching.

Within this crop, we establish UAV-to-satellite pixel correspondences using RoMa~\cite{edstedt2024roma} with the retrained weights released with AerialExtreMatch~\cite{wu2026aerialextrematch}. Each matched satellite pixel is converted through the crop geo-reference to a UTM coordinate $\mathbf q_{ij}\in\mathbb R^2$. On the UAV side, grid-based sampling preserves spatially distributed matches. When multiple correspondences refer to the same satellite location, neighborhood consistency in the reconstructed 3D point cloud removes ambiguous associations and retains the most reliable one.

To estimate a planar similarity transformation that aligns the local reconstruction with global UTM coordinates, we first map the reconstruction to 2D horizontal coordinates. Under the right--down--forward convention, the downward pitch $\theta_\ell$ of the reference camera defines the projection matrix:
\begin{equation}
\mathbf B_\ell
=
\begin{bmatrix}
1 & 0 & 0\\
0 & -\sin\theta_\ell & \cos\theta_\ell
\end{bmatrix}
\in\mathbb R^{2\times3}.
\label{eq:projection}
\end{equation}

The projected scene points and camera centers are:
\begin{equation}
\mathbf x_{ij}^{h,\ell}
=\mathbf B_\ell\mathbf X_{ij}^{\ell},
\qquad
\mathbf c_i^{h,\ell}
=\mathbf B_\ell\mathbf C_i^{\ell},
\label{eq:horizontal_projection}
\end{equation}
where $\mathbf x_{ij}^{h,\ell}$ and $\mathbf c_i^{h,\ell}$ are the local horizontal point and camera-center coordinates, respectively.

The retained matches form the weighted local-to-map correspondence set:
\begin{equation}
\mathcal C_\ell
=
\left\{
(\mathbf x_{ij}^{h,\ell},\mathbf q_{ij},w_{ij})
\right\},
\qquad w_{ij}\in[0,1],
\label{eq:correspondences}
\end{equation}
where $w_{ij}$ is the RoMa matching confidence retained for the correspondence; the same indices $(i,j)$ identify its originating UAV pixel $(u_{ij},v_{ij})$.

Each correspondence links a projected local point to its UTM position. We jointly estimate the metric scale, planar rotation, and horizontal translation as follows:
\begin{equation}
\begin{aligned}
(\widehat\alpha_\ell,\widehat\gamma_\ell,\widehat{\mathbf t}_\ell)
&=\operatorname*{arg\,min}_{\substack{\alpha_\ell>0,\,\gamma_\ell,\\
\mathbf t_\ell\in\mathbb R^2}}
\sum_{(\mathbf x,\mathbf q,w)\in\mathcal C_\ell}\\[-0.2em]
&\quad
w\left\|\mathbf q-\alpha_\ell\mathbf R_2(\gamma_\ell)\mathbf x
-\mathbf t_\ell\right\|_2^2,
\end{aligned}
\label{eq:alignment}
\end{equation}
where $\alpha_\ell$ is the metric scale, $\mathbf R_2(\gamma_\ell)\in\mathrm{SO}(2)$ is the planar rotation by $\gamma_\ell$, and $\mathbf t_\ell\in\mathbb R^2$ is the translation; hats denote their estimates.

We estimate these parameters using confidence-guided RANSAC~\cite{fischler1981ransac} and weighted-inlier refinement. Solutions with insufficient multi-frame support, inlier ratio, spatial coverage, or residual quality are rejected.

This gives the initial global trajectory:
\begin{equation}
\left\{
\begin{aligned}
\overline{\mathbf p}_i^\ell
&=\widehat{\alpha}_\ell
\mathbf R_2(\widehat{\gamma}_\ell)\mathbf c_i^{h,\ell}
+\widehat{\mathbf t}_\ell,\\
\overline\psi_i^\ell
&=\operatorname{wrap}\!\left(
\widehat\gamma_\ell+\Delta\psi_i^\ell
\right),
\end{aligned}
\right.
\label{eq:initial}
\end{equation}
where the relative yaw $\Delta\psi_i^\ell$ is obtained from the local camera trajectory, and $\operatorname{wrap}(\cdot)$ maps an angle to a fixed $2\pi$ interval.

The positions $\overline{\mathbf p}_i^\ell$ and headings $\overline\psi_i^\ell$ initialize the bearing refinement.

\subsection{Refining Position and Heading with Bearing Constraints}
\label{sec:bearing}

The preceding alignment depends on reconstructed 3D scene points and can therefore inherit depth and geometry errors. We refine its initial positions $\overline{\mathbf p}_i^\ell$ and headings $\overline\psi_i^\ell$ using only the directional consistency between each UAV observation and its matched UTM location. A single horizontal translation and heading correction is optimized for the complete window, preserving its reconstructed relative motion.

For a retained correspondence in $\mathcal C_\ell$, the associated UAV pixel $(u_{ij},v_{ij})$ defines the camera-frame ray $\mathbf r_{ij}^{c}=\mathbf K^{-1}[u_{ij},v_{ij},1]^\top$. Using the initial heading and the measured pitch $\theta_i$ and roll $\phi_i$, its horizontal ENU component is:
\begin{equation}
\mathbf h_{ij}
=
\left[
\mathbf R_{c\rightarrow e}
(\overline\psi_i^\ell,\theta_i,\phi_i)
\mathbf r_{ij}^{c}
\right]_{xy},
\label{eq:horizontal-ray}
\end{equation}
where $\mathbf R_{c\rightarrow e}(\cdot)\in\mathrm{SO}(3)$ is the 3D rotation from the camera frame to ENU, and $[\cdot]_{xy}$ extracts its East and North components.

The normalized image and map bearings are:
\begin{equation}
\left\{
\begin{aligned}
\overline{\mathbf d}_{ij}^{\mathrm{cam}}
&=\frac{\mathbf h_{ij}}{\|\mathbf h_{ij}\|_2},\\
\mathbf d_{ij}^{\mathrm{map}}(\mathbf p_i)
&=\frac{\mathbf q_{ij}-\mathbf p_i}
{\|\mathbf q_{ij}-\mathbf p_i\|_2}.
\end{aligned}
\right.
\label{eq:bearing-directions}
\end{equation}

Normalization removes the unknown camera-to-landmark distance, so this stage does not require reconstructed point depths or map elevations.

Let $\boldsymbol\delta_\ell=(\delta\mathbf t_\ell,\delta\psi_\ell)$ denote the window-level correction, where $\delta\mathbf t_\ell\in\mathbb R^2$ and $\delta\psi_\ell$ are the horizontal translation and heading correction, respectively. To preserve the reconstructed relative motion, we apply this correction rigidly about the window centroid $\boldsymbol\mu_\ell=N_\ell^{-1}\sum_{i=1}^{N_\ell} \overline{\mathbf p}_i^\ell$:
\begin{equation}
\mathbf p_i(\boldsymbol\delta_\ell)
=
\mathbf R_2(-\delta\psi_\ell)
(\overline{\mathbf p}_i^\ell-\boldsymbol\mu_\ell)
+\boldsymbol\mu_\ell
+\delta\mathbf t_\ell.
\label{eq:rigid}
\end{equation}

We reserve part of the retained correspondences for validation and denote the indices used for fitting by $\mathcal I_\ell^{\mathrm{fit}}$. The signed angular residual and the resulting window-level optimization are:
\begin{equation}
\left\{
\begin{aligned}
\operatorname{ang}(\mathbf a,\mathbf b)
&=\operatorname{atan2}
\!\left(\mathbf a\times\mathbf b,\mathbf a^\top\mathbf b\right),\\
\beta_{ij}(\boldsymbol\delta_\ell)
&=\operatorname{ang}\!\left(
\mathbf R_2(-\delta\psi_\ell)
\overline{\mathbf d}_{ij}^{\mathrm{cam}},
\mathbf d_{ij}^{\mathrm{map}}
(\mathbf p_i(\boldsymbol\delta_\ell))
\right),\\
\widehat{\boldsymbol\delta}_\ell
&=\operatorname*{arg\,min}_{\boldsymbol\delta_\ell}
\sum_{(i,j)\in\mathcal I_\ell^{\mathrm{fit}}}
n_{\ell i}^{-1/2}\rho_b\!\left(
\frac{\beta_{ij}(\boldsymbol\delta_\ell)}{\sigma_\beta}
\right),
\end{aligned}
\right.
\label{eq:bearing-refinement}
\end{equation}
where $\operatorname{atan2}(y,x)$ returns the signed angle in $(-\pi,\pi]$ whose sine and cosine are proportional to $y$ and $x$, respectively; $\mathbf a\times\mathbf b=a_Eb_N-a_Nb_E$ is the scalar 2D cross product; $n_{\ell i}$ is the number of fitting matches from frame $i$; $\rho_b$ is a robust loss; and $\sigma_\beta$ is the angular residual scale.

We compare the frame-averaged median angular error on held-out correspondences before and after refinement, retaining the correction only when the latter is lower. The accepted trajectory, with the metric scale inherited from the preceding alignment, is passed to the temporal estimator.

\subsection{Propagating and Validating the Temporal State}
\label{sec:temporal}

The preceding refinement provides intermittent map-referenced window trajectories. We propagate relative camera motion in a shared global state and incorporate each validated window estimate to obtain a continuous frame-level trajectory. For frame $k$, let $\mathbf x_k$ denote the global state and $\mathbf P_k\in\mathbb R^{7\times7}$ its covariance:
\begin{equation}
\mathbf x_k
=[E_k,N_k,v_{E,k},v_{N,k},\psi_k,\dot\psi_k,\log s_k]^\top.
\label{eq:state}
\end{equation}
where $(E_k,N_k)$ denotes horizontal position, $(v_{E,k},v_{N,k})$ denotes inter-frame horizontal displacement, $\psi_k$ is heading, $\dot\psi_k$ is heading change, and $s_k$ is metric scale.

Because every window has an independent local frame, consecutive windows are connected through their shared frames $\mathcal O_\ell=\mathcal W_{\ell-1}\cap\mathcal W_\ell$. Let $\mathbf c_i^{h,\ell}$ and $\mathbf p_i^{\mathrm{st}}$ be the local horizontal camera center and propagated global position of a shared frame, respectively, and let $\mathbf P_i^{p}$ be its $2\times2$ position-covariance block. We assign each shared frame an uncertainty weight and estimate the planar similarity transformation $\widehat{\mathcal T}_\ell$ into the propagated global frame:
\begin{equation}
\left\{
\begin{aligned}
\omega_i^o
&=\frac{1}{\operatorname{tr}(\mathbf P_i^p)+\epsilon_P},\\
\widehat{\mathcal T}_\ell
&=\operatorname*{arg\,min}_{\mathcal T\in\mathrm{Sim}(2)}
\sum_{i\in\mathcal O_\ell}
\omega_i^o
\left\|
\mathcal T(\mathbf c_i^{h,\ell})-\mathbf p_i^{\mathrm{st}}
\right\|_2^2,
\end{aligned}
\right.
\label{eq:overlap}
\end{equation}
where $\mathcal T(\cdot)$ applies a candidate planar similarity transformation, $\mathrm{Sim}(2)$ denotes the set of such transformations, $\operatorname{tr}(\cdot)$ denotes the matrix trace, and $\epsilon_P>0$ is a small stabilizing constant that prevents the weight from diverging when the position covariance approaches zero. The weight $\omega_i^o$ therefore reduces the influence of shared frames with high position uncertainty.

The estimated transformation carries the current window's relative positions and heading changes into the global state. If the overlap geometry is degenerate, the previous scale and heading are retained while the current relative motion is propagated.

Let $\mathbf x_k^-$ and $\mathbf P_k^-$ denote the predicted state and covariance obtained by propagating the preceding temporal state before any map update. Before processing the next window, we summarize the predicted position and heading uncertainties as follows:
\begin{equation}
\sigma_{p,k}
=\sqrt{\lambda_{\max}(\mathbf P_k^{-,p})},
\qquad
\sigma_{\psi,k}
=\sqrt{\mathbf P_k^-[\psi,\psi]},
\label{eq:search-uncertainty}
\end{equation}
where $\mathbf P_k^{-,p}$ is the horizontal-position covariance block, $\lambda_{\max}(\cdot)$ denotes its largest eigenvalue, and $\mathbf P_k^-[\psi,\psi]$ is the predicted heading variance. The resulting standard deviations $\sigma_{p,k}$ and $\sigma_{\psi,k}$ determine the spatial search margin and the range of heading hypotheses for the next satellite crop, respectively.

\begin{algorithm}[!t]
\DontPrintSemicolon
\caption{ObliqueLoc Localization Pipeline}
\label{alg:obliqueloc}
\SetKwInOut{Input}{Input}
\SetKwInOut{Output}{Output}
\footnotesize
\Input{Sequence $\mathcal I$; satellite map $\mathcal M$; calibration $\mathbf K$; onboard attitudes and heights; initial geographic prior.}
\Output{Map-referenced trajectory $\{(\widehat{\mathbf p}_k,\widehat\psi_k)\}_{k=1}^{N}$.}
$\{\mathcal W_\ell\}_{\ell=1}^{L}\leftarrow\textsc{SlidingWindows}(\mathcal I)$; initialize $(\mathbf x,\mathbf P)$ from the prior\;
\For{$\ell=1$ \KwTo $L$}{
    $\{\mathbf X_{ij}^{\ell},\mathbf C_i^{\ell}\}\leftarrow\textsc{VGGT}(\mathcal W_\ell)$\;
    Predict uncertainty-guided satellite crops from $(\mathbf x,\mathbf P)$\;
    $\mathcal C_\ell\leftarrow\textsc{MatchAndFilter}(\mathcal W_\ell,\mathcal M)$\;
    \If{$\mathcal C_\ell$ passes geometric validation}{
        $(\widehat\alpha_\ell,\widehat\gamma_\ell,\widehat{\mathbf t}_\ell)\leftarrow\textsc{WeightedSim2}(\mathcal C_\ell)$\;
        $\{\overline{\mathbf p}_i^\ell,\overline\psi_i^\ell\}\leftarrow\textsc{ApplyAlignment}(\widehat\alpha_\ell,\widehat\gamma_\ell,\widehat{\mathbf t}_\ell)$\;
        $\widehat{\boldsymbol\delta}_\ell\leftarrow\textsc{BearingRefine}(\mathcal C_\ell)$\;
        Retain the correction only if the held-out angular error decreases\;
        Align shared frames and form window observations $(\mathbf z_{k,\ell},\boldsymbol\Sigma_{k,\ell}^{\mathrm{obs}})$\;
    }
    \ForEach{frame $k$ processed in temporal order}{
        $(\mathbf x_k^-,\mathbf P_k^-)\leftarrow\textsc{Propagate}(\mathbf x_{k-1},\mathbf P_{k-1})$\;
        \eIf{a window observation exists and $D_{k,\ell}$ passes the NIS gate}{
            $(\mathbf x_k,\mathbf P_k)\leftarrow\textsc{EKFUpdate}(\mathbf x_k^-,\mathbf P_k^-)$\;
        }{
            $(\mathbf x_k,\mathbf P_k)\leftarrow(\mathbf x_k^-,\mathbf P_k^-)$\;
        }
        $(\widehat{\mathbf p}_k,\widehat\psi_k)\leftarrow([E_k,N_k]^\top,\psi_k)$\;
    }
}
\Return{$\{(\widehat{\mathbf p}_k,\widehat\psi_k)\}_{k=1}^{N}$}\;
\end{algorithm}

Before incorporating a validated window estimate into the temporal state, we test its consistency with the prediction. The observation $\mathbf z_{k,\ell}$ contains the horizontal position and heading of frame $k$ estimated from window $\ell$, and $\boldsymbol\Sigma_{k,\ell}^{\mathrm{obs}}$ describes their uncertainty. Under the state ordering above, the fixed selection matrix $\mathbf H$ extracts the first, second, and fifth components of $\mathbf x_k^-$, such that $\mathbf H\mathbf x_k^-=[E_k^-,N_k^-,\psi_k^-]^\top$. The consistency statistics are computed as follows:
\begin{equation}
\left\{
\begin{aligned}
\boldsymbol\nu_{k,\ell}
&=\mathbf z_{k,\ell}-\mathbf H\mathbf x_k^-,\\
\mathbf S_{k,\ell}
&=\mathbf H\mathbf P_k^-\mathbf H^\top
+\boldsymbol\Sigma_{k,\ell}^{\mathrm{obs}},\\
D_{k,\ell}
&=\boldsymbol\nu_{k,\ell}^\top
\mathbf S_{k,\ell}^{-1}\boldsymbol\nu_{k,\ell}.
\end{aligned}
\right.
\label{eq:innovation-gate}
\end{equation}
where $\boldsymbol\nu_{k,\ell}\in\mathbb R^3$ is the measurement innovation, namely the residual between the window observation and its prediction; $\mathbf S_{k,\ell}\in\mathbb R^{3\times3}$ is its covariance; and $D_{k,\ell}$ is the Normalized Innovation Squared (NIS) statistic.

The heading component of $\boldsymbol\nu_{k,\ell}$ is angle-wrapped. Comparing $D_{k,\ell}$ with the appropriate chi-square threshold rejects observations whose discrepancy is too large relative to the combined state and observation uncertainty. Accepted observations update the state and covariance through an Extended Kalman Filter (EKF)~\cite{thrun2005probabilistic}; otherwise, the prediction is retained. A large map correction is reconsidered only when it is supported by consistent observations from consecutive overlapping windows.

Together, overlap-based propagation, covariance-guided satellite search, NIS gating, and EKF updates form a closed temporal loop: the propagated state guides the next satellite search, and each validated map observation corrects the state. This process converts intermittent window estimates into a continuous frame-level trajectory with globally referenced position and heading while preserving the metric scale established by the window alignment. Algorithm~\ref{alg:obliqueloc} summarizes the complete pipeline.

%% file: sec/4_experiments.tex
\section{Experiments}
\label{sec:experiments}

\subsection{Experimental Setup}

\subsubsection{Datasets}
\begin{figure}[!t]
    \centering
    \includegraphics[width=\linewidth]{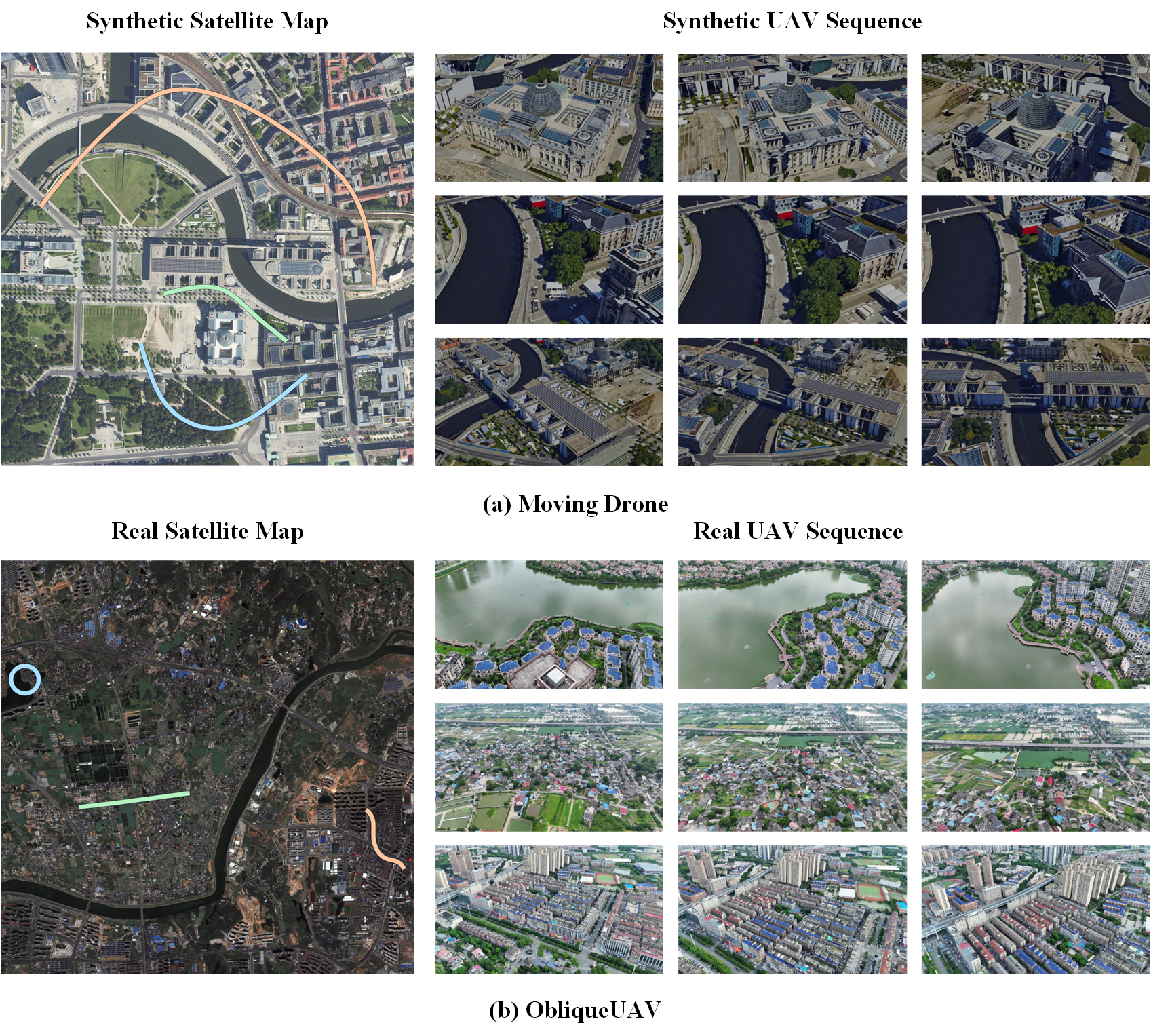}
    \caption{Overview of the datasets. (a) Moving Drone: Synthetic satellite image and synthetic UAV image sequence. (b) Oblique UAV: Real satellite image and real UAV image sequence.}
    \label{fig:dataset_overview}
\end{figure}

We evaluate on two complementary datasets. \textbf{MovingDrone}~\cite{dhaouadi2026orthotrack} is a synthetic benchmark with 194 trajectories, frame-level 6-DoF ground-truth poses, and co-registered satellite maps and DSMs at 0.20~m resolution. Its camera pitch spans $-89.9^\circ$ to $-7.4^\circ$, covering nearly the full downward-pitch range. For real-world validation, we construct \textbf{ObliqueUAV}, containing 139 videos with straight, curved, and orbit trajectories, relative heights of 149.2--255.4~m, and strongly oblique pitch angles of $-40.5^\circ$ to $-26.8^\circ$. Frames are sampled at 1~fps with RTK/inertial poses. We provide co-registered satellite maps and DSMs at 0.30~m resolution for DSM-dependent baselines, while ObliqueLoc uses only the satellite maps. Fig.~\ref{fig:dataset_overview} illustrates this synthetic-to-real evaluation, which tests localization under varied viewpoints and trajectory patterns. ObliqueUAV will be publicly released upon publication.

\begin{figure*}[!t]
\centering
\includegraphics[width=\textwidth]{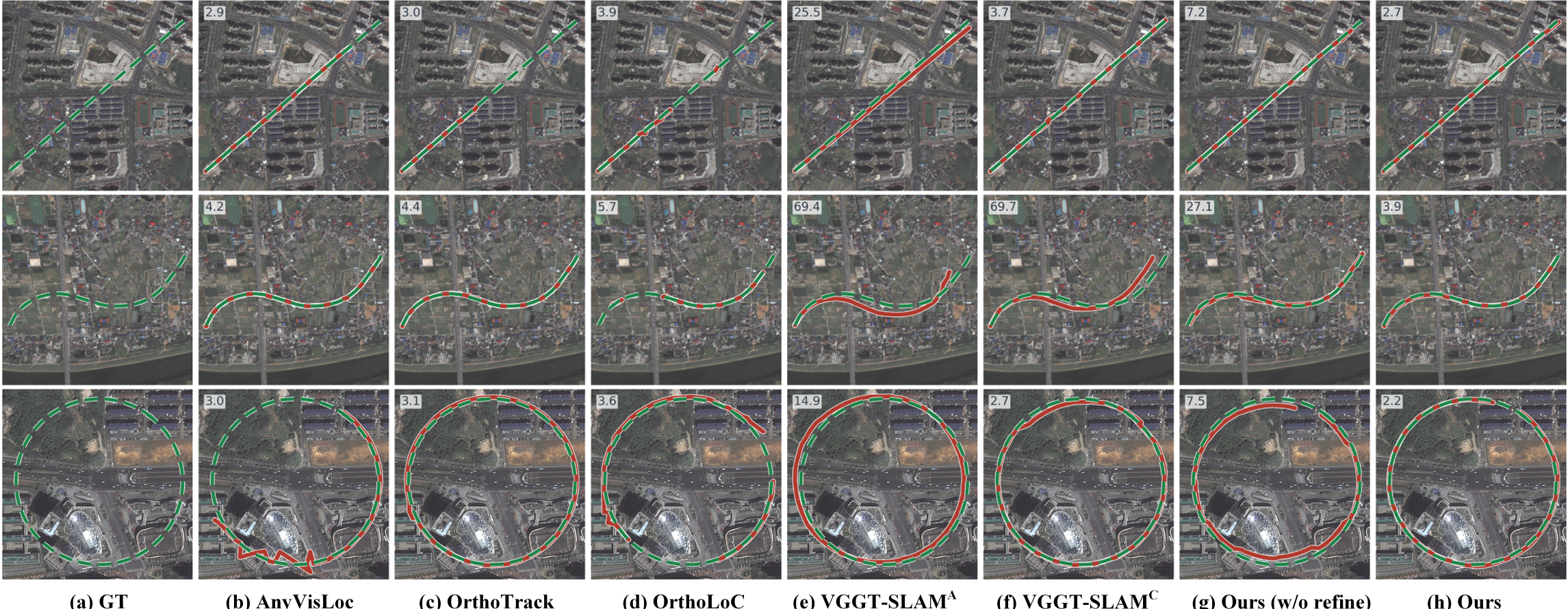}
\caption{Trajectory comparison on representative ObliqueUAV sequences. Green dashed curves denote ground truth, red solid curves denote predictions, and the white box in the upper-left corner reports the median position error in meters.}
\label{fig:trajectory_comparison}
\end{figure*}

\subsubsection{Evaluation metrics}
We evaluate performance using five metrics: (1) coverage (\%), the percentage of evaluated frames with valid pose estimates; (2) position/yaw Recall@1/3/5 (m, $^\circ$), the percentage of frames below each error threshold, with invalid outputs counted as misses; (3) median and (4) P95 position/yaw errors (m, $^\circ$), both computed over valid outputs; and (5) processing time (s/frame), the average localization time per frame. Higher coverage and recall, and lower errors and processing time, indicate better performance. Evaluated frames are sampled frames covered by at least one complete inference window. Metrics are aggregated across trajectories without post-hoc alignment. Yaw error is the wrapped absolute difference between estimated and reference compass headings.

\subsubsection{Baseline methods}
We compare three groups of baselines. \textbf{DSM-assisted geo-localization methods} use AnyVisLoc (RoMa+PnP)~\cite{ye2025anyvisloc}, OrthoLoC~\cite{dhaouadi2025ortholoc}, and OrthoTrack~\cite{dhaouadi2026orthotrack} to recover map-referenced poses. \textbf{Scale-aligned sequence-only methods} initialize ORB-SLAM3~\cite{campos2021orbslam3}, DROID-SLAM~\cite{teed2021droidslam}, and VGGT-SLAM~\cite{maggio2025vggtslam} from the first global pose and propagate relative motion. \textbf{Periodically re-anchored sequence methods} match a UAV frame to a prior-guided satellite crop every 7~s and use DSM-assisted PnP for absolute pose correction. Both $A$ and $C$ use first-pose anchoring, but only $C$ receives further map correction every 7~s, matching the visual-observation interval of ObliqueLoc. ObliqueLoc instead performs window-level trajectory correction using satellite-map matching without DSMs.

\subsubsection{Implementation details}
ObliqueLoc uses the public pretrained VGGT weights~\cite{wang2025vggt}. For image matching, we use the RoMa~\cite{edstedt2024roma} checkpoint retrained and released with AerialExtreMatch~\cite{wu2026aerialextrematch}. Each window contains $N_\ell=10$ frames, the window stride is $S=7$ frames, and all parameters are fixed across datasets. The first-frame ground-truth pose initializes only the first satellite search; no subsequent ground-truth global pose is provided. For each frame, the pitch and roll angles and relative height are obtained from onboard sensors. All experiments run on one NVIDIA GeForce RTX 4090 GPU.

\begin{table*}[!t]
\centering
\caption{Quantitative comparison on MovingDrone and ObliqueUAV. Superscripts $A$ and $C$ both indicate first-pose anchoring; only $C$ performs periodic absolute re-anchoring every 7~s. The best results are highlighted in \textbf{bold}.}
\label{tab:results}
\small
\setlength{\tabcolsep}{3pt}
\renewcommand{\arraystretch}{1.18}

\resizebox{\textwidth}{!}{%
\begin{tabular}{@{}l*{6}{c}@{\hspace{10pt}}*{6}{c}@{}}
\toprule
& \multicolumn{6}{c}{\textbf{MovingDrone}}
& \multicolumn{6}{c}{\textbf{ObliqueUAV}} \\
\cmidrule(lr){2-7}
\cmidrule(lr){8-13}

\textbf{Method}
& \shortstack{Cov.}
& \shortstack{Pos. R@1/3/5}
& \shortstack{Yaw R@1/3/5}
& \shortstack{Pos. Med.}
& \shortstack{Yaw Med.}
& \shortstack{Time}
& \shortstack{Cov.}
& \shortstack{Pos. R@1/3/5}
& \shortstack{Yaw R@1/3/5}
& \shortstack{Pos. Med.}
& \shortstack{Yaw Med.}
& \shortstack{Time} \\
\midrule
\multicolumn{13}{@{}l}{\textbf{A. DSM-Assisted Geo-Localization Methods}} \\
AnyVisLoc~\cite{ye2025anyvisloc}
& 100.00 & 70.98/95.62/98.49 & 95.69/98.49/98.99 & 0.567 & 0.093 & 7.29
& 99.79 & 0.84/8.66/22.52 & 15.69/58.27/88.95 & 9.117 & 2.637 & 15.68 \\
OrthoLoC~\cite{dhaouadi2025ortholoc}
& 85.13 & 64.30/80.46/82.18 & 79.81/81.97/82.26 & \textbf{0.478} & \textbf{0.086} & 9.64
& 71.92 & 0.35/4.36/10.84 & 13.30/43.42/58.13 & 12.127 & 2.516 & 15.67 \\
OrthoTrack~\cite{dhaouadi2026orthotrack}
& 100.00 & 51.15/87.21/96.12 & 90.95/96.19/97.27 & 0.975 & 0.139 & 0.16
& 92.82 & 0.35/7.74/22.52 & 13.58/53.41/78.54 & 8.422 & 2.504 & 0.41 \\
\midrule
\multicolumn{13}{@{}l}{\textbf{B. Scale-Aligned Sequence-Only Methods}} \\
ORB-SLAM3$^A$~\cite{campos2021orbslam3}
& 85.06 & 3.66/12.43/18.18 & 45.55/46.12/46.12 & 14.536 & 0.363 & 0.13
& 82.90 & 0.14/1.27/2.74 & 43.77/54.89/56.72 & 68.294 & 0.868 & 0.38 \\
DROID-SLAM$^A$~\cite{teed2021droidslam}
& 100.00 & 40.01/49.07/56.03 & 67.89/68.53/68.61 & 3.220 & 0.181 & \textbf{0.10}
& 100.00 & 0.99/1.13/1.55 & \textbf{74.81/100.00/100.00} & 342.768 & \textbf{0.609} & \textbf{0.12} \\
VGGT-SLAM$^A$~\cite{maggio2025vggtslam}
& 92.74 & 1.65/3.95/7.40 & 34.99/61.21/64.30 & 37.562 & 1.554 & 2.62
& 99.72 & 2.39/6.33/8.73 & 39.83/68.61/85.57 & 43.570 & 1.438 & 6.47 \\
\midrule
\multicolumn{13}{@{}l}{\textbf{C. Periodically Re-Anchored Sequence Methods}} \\
ORB-SLAM3$^C$~\cite{campos2021orbslam3}
& 85.06 & 9.05/30.96/46.34 & 55.39/67.96/67.96 & 4.460 & 0.314 & 0.21
& 82.90 & 0.14/0.70/2.39 & 29.20/44.19/54.05 & 54.738 & 2.273 & 1.07 \\
DROID-SLAM$^C$~\cite{teed2021droidslam}
& 100.00 & 46.19/53.23/65.73 & 72.92/73.85/73.92 & 1.807 & 0.238 & 0.32
& 100.00 & 0.56/0.77/1.34 & 49.12/84.24/100.00 & 342.768 & 1.013 & 1.42 \\
VGGT-SLAM$^C$~\cite{maggio2025vggtslam}
& 92.74 & 1.51/4.17/7.90 & 43.25/62.57/64.22 & 26.553 & 1.205 & 2.85
& 99.72 & 1.76/5.35/9.08 & 22.38/52.50/79.24 & 39.350 & 2.840 & 7.76 \\
\midrule
\textbf{ObliqueLoc (Ours)}
& \textbf{100.00} & \textbf{50.66/94.12/97.35} & \textbf{92.87/98.82/99.19} & 0.990 & 0.248 & 2.491
& \textbf{100.00} & \textbf{5.03/40.16/78.72} & 6.12/56.05/87.90 & \textbf{3.386} & 2.760 & 2.792 \\

\bottomrule
\end{tabular}%
}
\end{table*}

\subsection{Comparison with Existing Methods}

Table~\ref{tab:results} summarizes the results on both datasets. On MovingDrone, DSM-assisted methods achieve lower median position errors, while AnyVisLoc yields higher position recall. Nevertheless, ObliqueLoc achieves complete coverage and outperforms all sequence-only baselines in position recall. Notably, without map-side 3D priors, ObliqueLoc achieves competitive accuracy with DSM-assisted methods on MovingDrone and superior performance on real ObliqueUAV. DSM degradation experiments reveal the sensitivity of existing methods to DSM quality, while matching experiments highlight the dependence of cross-view matching on accurate scale and heading alignment. On ObliqueUAV, ObliqueLoc achieves the lowest median position error and highest position recall at all thresholds, with complete coverage.

Fig.~\ref{fig:trajectory_comparison} compares representative trajectories. ObliqueLoc better follows the ground truth than sequence baselines, while comparison with the unrefined variant confirms the benefit of bearing refinement.

\begin{figure}[!t]
	\centering
	\includegraphics[width=0.92\linewidth]{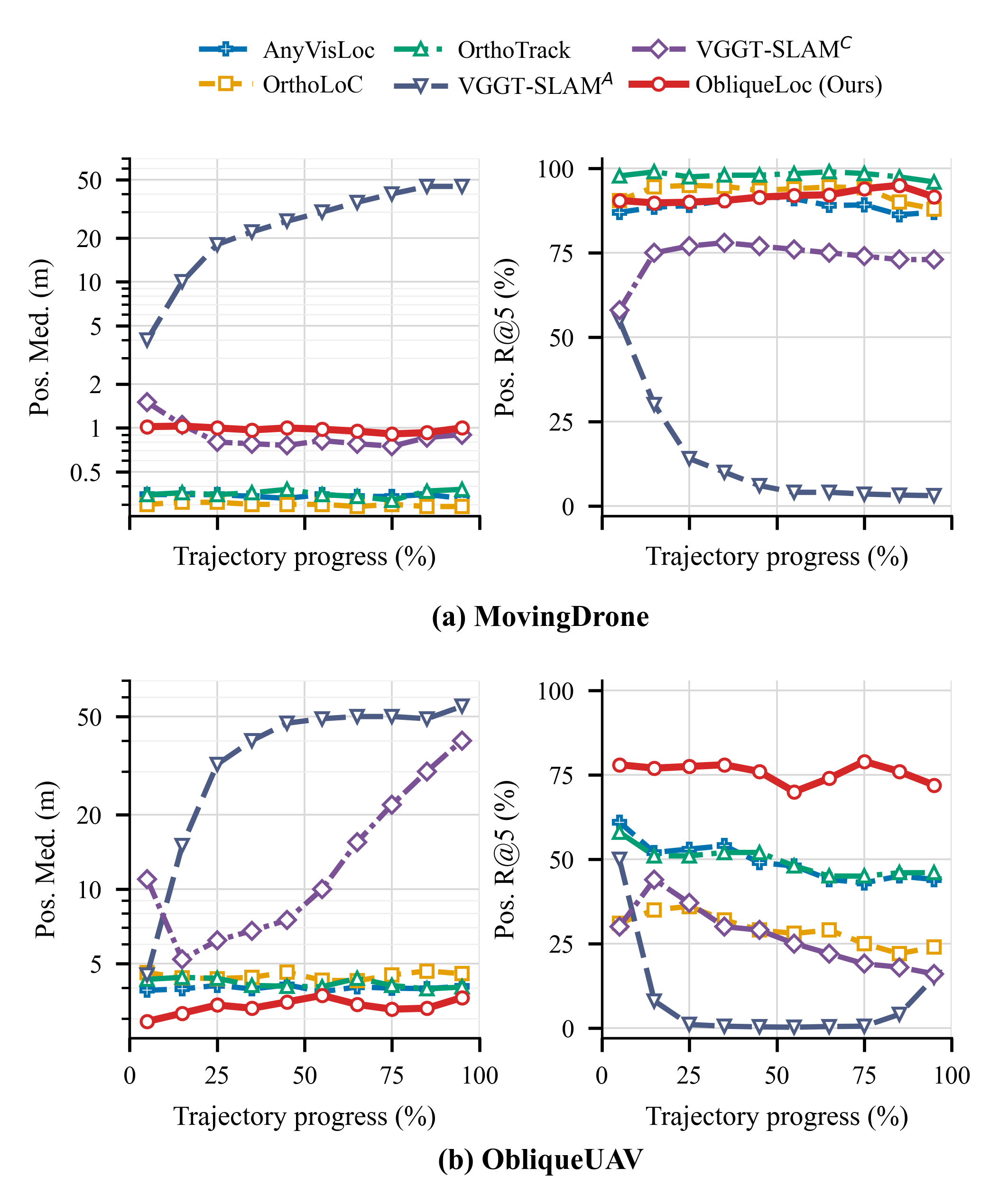}
	\caption{Position accuracy over normalized trajectory progress. The top and bottom rows report MovingDrone and ObliqueUAV, respectively; the left and right columns show median position error and position recall at 5~m.}
	\label{fig:trajectory_progress}
\end{figure}

Fig.~\ref{fig:trajectory_progress} shows that ObliqueLoc maintains stable position accuracy and R@5 throughout both datasets, whereas VGGT-SLAM suffers from substantial accumulated drift, particularly on ObliqueUAV. Periodic re-anchoring mitigates but does not eliminate this drift.

Despite its position accuracy, ObliqueLoc does not consistently improve heading estimation, with several sequence baselines achieving lower median yaw errors on ObliqueUAV. Its computational efficiency also remains limited compared with lightweight SLAM methods. Thus, ObliqueLoc primarily targets accurate and continuous map-referenced position localization.

\subsection{Ablation Study}

Table~\ref{tab:ablation} reports the cumulative contributions of the three localization stages. Metric alignment provides an initial metric reference, while bearing refinement accounts for the main position accuracy gains on both datasets, substantially reducing median error and improving R@5 without constructing DSM-derived 3D map points.

\begin{table*}[!t]
	\centering
	\caption{Cumulative ablation of metric alignment, bearing refinement, and temporal regulation on MovingDrone and ObliqueUAV. The best results are highlighted in \textbf{bold}.}
	\label{tab:ablation}
	\small
	\setlength{\tabcolsep}{3pt}
	\renewcommand{\arraystretch}{1.12}
	\resizebox{\textwidth}{!}{%
		\begin{tabular}{lcccccccccc}
			\toprule
			\multirow{2}{*}{Ablation Configuration} & \multicolumn{5}{c}{MovingDrone} & \multicolumn{5}{c}{ObliqueUAV} \\
			\cmidrule(lr){2-6}\cmidrule(lr){7-11}
			& Cov. & Pos. R@1/3/5 & Yaw R@1/3/5 & Pos. Med. & Yaw Med. & Cov. & Pos. R@1/3/5 & Yaw R@1/3/5 & Pos. Med. & Yaw Med. \\
			\midrule
			Metric Alignment & 92.6 & 1.27/10.33/20.10 & 73.32/93.95/95.86 & 14.079 & 0.55 & 99.6 & 0.40/3.09/8.38 & \textbf{10.89}/53.15/92.20 & 16.704 & 2.89 \\
			\quad + Bearing Refinement & 93.5 & 44.93/86.86/92.56 & 90.88/94.68/95.71 & 1.109 & \textbf{0.19} & 99.7 & 3.29/35.49/68.59 & 9.19/\textbf{58.56}/\textbf{95.44} & 3.728 & \textbf{2.74} \\
			\textbf{\quad + Temporal Regulation (Ours)} & \textbf{100.0} & \textbf{50.66/94.12/97.35} & \textbf{92.87/98.82/99.19} & \textbf{0.990} & 0.25 & \textbf{100.0} & \textbf{5.03/40.16/78.72} & 6.12/56.05/87.90 & \textbf{3.386} & 2.76 \\
			\bottomrule
		\end{tabular}
	}
\end{table*}

Temporal regulation further improves localization continuity, achieving complete coverage and additional gains in position accuracy and recall on both datasets. However, heading accuracy does not improve consistently, indicating that its primary contribution lies in maintaining continuous map-referenced position estimates rather than heading refinement.

\subsection{Sensitivity Analysis}

\begin{figure}[!t]
	\centering
	\includegraphics[width=0.92\linewidth]{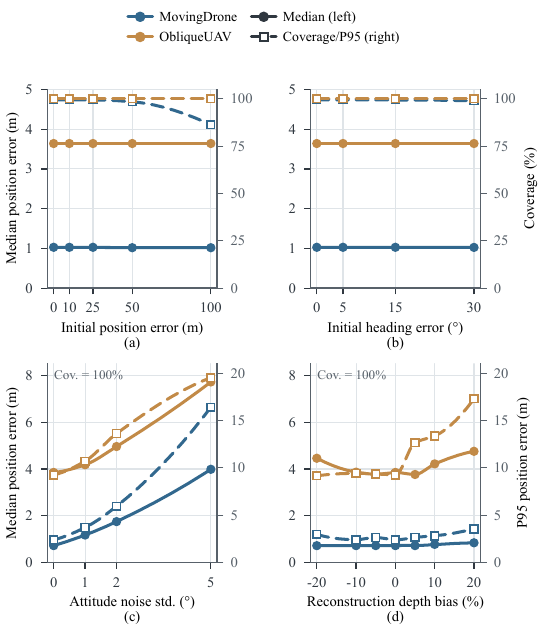}
	\caption{\centering Robustness to initialization and sensor uncertainties. Solid and dashed curves denote median position error and coverage (a,b) or P95 error (c,d), respectively.}
	\label{fig:perturbation_sensitivity}
\end{figure}

Fig.~\ref{fig:perturbation_sensitivity} evaluates the sensitivity of ObliqueLoc to prior uncertainty, attitude noise, and depth bias. Position and heading priors mainly affect initialization availability, with little impact on post-initialization accuracy. In contrast, attitude noise noticeably degrades localization accuracy, whereas radial depth bias has a comparatively limited effect, with coverage maintained in all controlled trials. These results are consistent with the method design: attitude directly affects ray projection and bearing refinement, while the refinement objective is depth-decoupled and reconstructed depth is used only for initial metric alignment.

\subsection{Computational Efficiency}

Using five keyframes after initialization and a coarse RoMa resolution of 448, the optimized implementation requires 2.491 and 2.792~s/frame on MovingDrone and ObliqueUAV, respectively, on an NVIDIA RTX 4090, reducing runtime by 28.9\% and 29.3\% over full-frame matching. The 2.642~s/frame average comprises local reconstruction (0.213), inter-frame flow (0.223), candidate search (2.199), bearing refinement (0.007), and temporal update ($<0.001$~s/frame). Candidate search comprises cross-view matching (1.042), correspondence construction (0.631), metric alignment (0.356), satellite cropping (0.164), and cross-frame consistency (0.006~s/frame); peak allocated GPU memory is 10.32~GB.

\FloatBarrier

%% file: sec/5_conclusion.tex
\section{Conclusion}
\label{sec:conclusion}

This paper introduced ObliqueLoc for continuous oblique-view UAV geo-localization with a geo-referenced 2D satellite map as the only global map reference. ObliqueLoc aligns locally reconstructed geometry with the satellite map, refines horizontal position and yaw using bearing constraints, and uses propagated state uncertainty to guide search and visual updates. We also introduced ObliqueUAV, a real-world benchmark with continuous oblique-view trajectories and frame-level global poses. Experiments on MovingDrone and ObliqueUAV show that online local reconstruction can support continuous oblique-view geo-localization with a 2D satellite map, without map-side elevation. On ObliqueUAV, ObliqueLoc achieves 100\% coverage and a median horizontal error of 3.386~m.

%% file: main.bbl
\begin{thebibliography}{10}
\providecommand{\url}[1]{#1}
\csname url@rmstyle\endcsname
\providecommand{\newblock}{\relax}
\providecommand{\bibinfo}[2]{#2}
\providecommand\BIBentrySTDinterwordspacing{\spaceskip=0pt\relax}
\providecommand\BIBentryALTinterwordstretchfactor{4}
\providecommand\BIBentryALTinterwordspacing{\spaceskip=\fontdimen2\font plus
\BIBentryALTinterwordstretchfactor\fontdimen3\font minus
  \fontdimen4\font\relax}
\providecommand\BIBforeignlanguage[2]{{%
\expandafter\ifx\csname l@#1\endcsname\relax
\typeout{** WARNING: IEEEtran.bst: No hyphenation pattern has been}%
\typeout{** loaded for the language `#1'. Using the pattern for}%
\typeout{** the default language instead.}%
\else
\language=\csname l@#1\endcsname
\fi
#2}}

\bibitem{yan2023renderandcompare}
S.~Yan, X.~Cheng, Y.~Liu, J.~Zhu, R.~Wu, Y.~Liu, and M.~Zhang,
  ``{Render-and-compare: Cross-view 6-DoF localization from noisy prior},'' in
  \emph{IEEE International Conference on Multimedia and Expo}, 2023, pp.
  2171--2176.

\bibitem{zhu2024lodloc}
J.~Zhu, S.~Yan, L.~Wang, S.~Zhang, Y.~Liu, and M.~Zhang, ``{LoD-Loc: Aerial
  visual localization using LoD 3D map with neural wireframe alignment},'' in
  \emph{Advances in Neural Information Processing Systems}, vol.~37, 2024, pp.
  119\,063--119\,098.

\bibitem{dhaouadi2026orthotrack}
O.~Dhaouadi, Z.~Bauer, J.~M. Meier, O.~Wysocki, M.~Pollefeys, and D.~Cremers,
  ``{OrthoTrack: Continuous 6-DoF UAV trajectory estimation anchored in public
  orthophotos},'' in \emph{European Conference on Computer Vision}, 2026, pp.
  55--73.

\bibitem{zheng2020university1652}
Z.~Zheng, Y.~Wei, and Y.~Yang, ``{University-1652: A multi-view multi-source
  benchmark for drone-based geo-localization},'' in \emph{ACM International
  Conference on Multimedia}, 2020, pp. 1395--1403.

\bibitem{liu2026bearinguav}
K.~Liu, H.~Zhou, R.~Xu, P.~Wang, M.~Song, and H.~Zhang, ``{Beyond matching to
  tiles: Bridging unaligned aerial and satellite views for vision-only UAV
  navigation},'' in \emph{Proceedings of the IEEE/CVF Conference on Computer
  Vision and Pattern Recognition}, 2026, pp. 5359--5368.

\bibitem{li2026unicvgl}
\BIBentryALTinterwordspacing
H.~Li, W.~Yang, F.~Xu, H.~Tan, H.~Zhang, S.~Li, and G.-S. Xia, ``{Unifying UAV
  cross-view geo-localization via 3D geometric perception},'' \emph{arXiv
  preprint arXiv:2604.01747}, 2026. [Online]. Available:
  \url{https://arxiv.org/abs/2604.01747}
\BIBentrySTDinterwordspacing

\bibitem{campos2021orbslam3}
C.~Campos, R.~Elvira, J.~J.~G. Rodr{\'i}guez, J.~M.~M. Montiel, and J.~D.
  Tard{\'o}s, ``{ORB-SLAM3: An accurate open-source library for visual,
  visual-inertial, and multimap SLAM},'' \emph{IEEE Transactions on Robotics},
  vol.~37, no.~6, pp. 1874--1890, 2021.

\bibitem{wang2025vggt}
J.~Wang, M.~Chen, N.~Karaev, A.~Vedaldi, C.~Rupprecht, and D.~Novotny, ``{VGGT:
  Visual geometry grounded transformer},'' in \emph{Proceedings of the IEEE/CVF
  Conference on Computer Vision and Pattern Recognition}, 2025, pp. 5294--5306.

\bibitem{liu2025slam3r}
Y.~Liu, S.~Dong, S.~Wang, Y.~Yin, Y.~Yang, Q.~Fan, and B.~Chen, ``{SLAM3R:
  Real-time dense scene reconstruction from monocular RGB videos},'' in
  \emph{Proceedings of the IEEE/CVF Conference on Computer Vision and Pattern
  Recognition}, 2025, pp. 16\,651--16\,662.

\bibitem{wu2024uavd4l}
R.~Wu, X.~Cheng, J.~Zhu, Y.~Liu, M.~Zhang, and S.~Yan, ``{UAVD4L: A large-scale
  dataset for UAV 6-DoF localization},'' in \emph{International Conference on
  3D Vision}, 2024, pp. 1574--1583.

\bibitem{zhu2025lodlocv2}
J.~Zhu, S.~Peng, L.~Wang, H.~Tan, Y.~Liu, M.~Zhang, and S.~Yan, ``{LoD-Loc v2:
  Aerial visual localization over low level-of-detail city models using
  explicit silhouette alignment},'' in \emph{Proceedings of the IEEE/CVF
  International Conference on Computer Vision}, 2025, pp. 26\,610--26\,621.

\bibitem{peng2026lodlocv3}
S.~Peng, J.~Zhu, X.~Li, K.~Yang, Y.~Liu, M.~Zhang, and S.~Yan, ``{LoD-Loc v3:
  Generalized aerial localization in dense cities using instance silhouette
  alignment},'' in \emph{Proceedings of the IEEE/CVF Conference on Computer
  Vision and Pattern Recognition}, 2026, pp. 12\,193--12\,205.

\bibitem{ye2025anyvisloc}
Y.~Ye, X.~Teng, S.~Chen, L.~Liu, K.~Wang, X.~Song, and Z.~Li, ``{Exploring the
  best way for UAV visual localization under low-altitude multi-view
  observation condition: A benchmark},'' in \emph{Proceedings of the IEEE/CVF
  Conference on Computer Vision and Pattern Recognition (CVPR) Findings}, 2026,
  pp. 1731--1741.

\bibitem{wu2026aerialextrematch}
R.~Wu, Z.~Huang, X.~He, Y.~Liu, S.~Yan, S.~Peng, M.~Zhang, and X.~Zhou,
  ``{AerialExtreMatch: A benchmark for extreme-view image matching and
  localization},'' \emph{IEEE Robotics and Automation Letters}, vol.~11, no.~6,
  pp. 6951--6958, 2026.

\bibitem{dhaouadi2025ortholoc}
O.~Dhaouadi, R.~Marin, J.~M. Meier, J.~Kaiser, and D.~Cremers, ``{OrthoLoC: UAV
  6-DoF localization and calibration using orthographic geodata},'' in
  \emph{Advances in Neural Information Processing Systems, Datasets and
  Benchmarks Track}, vol.~38, 2025, pp. 37\,086--37\,123.

\bibitem{cheng2026pilot}
X.~Cheng, L.~Wang, Y.~Liu, X.~Liu, H.~Tan, Y.~Liu, M.~Zhang, and S.~Yan,
  ``{PiLoT: Neural pixel-to-3D registration for UAV-based ego and target
  geo-localization},'' in \emph{Proceedings of the IEEE/CVF Conference on
  Computer Vision and Pattern Recognition}, 2026, pp. 5379--5388.

\bibitem{deng2026aeromap3d}
\BIBentryALTinterwordspacing
Z.~Deng and L.~Sentis, ``{AeroMap3D: Anchoring monocular UAV 6-DoF localization
  to visual-geometric-semantic map priors},'' \emph{arXiv preprint
  arXiv:2607.14009}, 2026. [Online]. Available:
  \url{https://arxiv.org/abs/2607.14009}
\BIBentrySTDinterwordspacing

\bibitem{qiao2026offnadirloc}
Q.~Qiao, W.~Liu, T.~Liu, J.~Shu, and P.~Wang, ``{OffNadirLoc: Benchmark and
  framework for challenging UAV-to-satellite geo-localization under large
  off-nadir views},'' in \emph{Proceedings of the IEEE/CVF Conference on
  Computer Vision and Pattern Recognition (CVPR) Findings}, 2026, pp.
  6394--6403.

\bibitem{edstedt2024roma}
J.~Edstedt, Q.~Sun, G.~B{\"o}kman, M.~Wadenb{\"a}ck, and M.~Felsberg, ``{RoMa}:
  Robust dense feature matching,'' in \emph{Proceedings of the IEEE/CVF
  Conference on Computer Vision and Pattern Recognition}, 2024, pp.
  19\,790--19\,800.

\bibitem{fischler1981ransac}
M.~A. Fischler and R.~C. Bolles, ``Random sample consensus: A paradigm for
  model fitting with applications to image analysis and automated
  cartography,'' \emph{Communications of the ACM}, vol.~24, no.~6, pp.
  381--395, 1981.

\bibitem{thrun2005probabilistic}
S.~Thrun, W.~Burgard, and D.~Fox, \emph{Probabilistic Robotics}.\hskip 1em plus
  0.5em minus 0.4em\relax Cambridge, MA, USA: MIT Press, 2005.

\bibitem{teed2021droidslam}
Z.~Teed and J.~Deng, ``{DROID-SLAM}: Deep visual {SLAM} for monocular, stereo,
  and {RGB-D} cameras,'' in \emph{Advances in Neural Information Processing
  Systems}, vol.~34, 2021, pp. 16\,558--16\,569.

\bibitem{maggio2025vggtslam}
D.~Maggio, H.~Lim, and L.~Carlone, ``{VGGT-SLAM: Dense RGB SLAM Optimized on
  the SL(4) Manifold},'' in \emph{Advances in Neural Information Processing
  Systems}, vol.~38, 2025.

\end{thebibliography}
